\pdfoutput=1

\documentclass[10pt,twocolumn,letterpaper]{article}

\PassOptionsToPackage{table}{xcolor}

\usepackage[pagenumbers]{iccv}

\usepackage{array}
\usepackage{multirow}
\usepackage{float}
\usepackage{microtype}

\floatstyle{ruled}
\newfloat{algorithm}{tbp}{loa}
\floatname{algorithm}{Algorithm}

\definecolor{oursgreen}{HTML}{1A636E}
\definecolor{tableyellow}{RGB}{250,242,233}
\definecolor{tablegreen}{RGB}{15,203,150}
\definecolor{tablepink}{RGB}{240,82,156}

\newcommand{\ours}{UniVIA\xspace}
\newcommand{\loss}{SBFL\xspace}

\definecolor{iccvblue}{rgb}{0.21,0.49,0.74}
\usepackage[
  breaklinks,
  colorlinks,
  allcolors=iccvblue,
  pdftitle={UniVIA: A Unified Video Intelligence Architecture for Offline Understanding and Duplex Streaming Interaction},
  pdfauthor={Weisong Liu, Zheng Chang, Yin Xie, Feilong Tang, Zhangquan Chen, Xiang An, Xiangru Chen, Zheyu Yang, Ziyong Feng, Jiankang Deng, Zhaoxiang Zhang}
]{hyperref}

\title{UniVIA: A Unified Video Intelligence Architecture for Offline Understanding and Duplex Streaming Interaction}

\author{%
  Weisong Liu$^{1,*}$ \quad
  Zheng Chang$^{2,*}$ \quad
  Yin Xie$^{3,\ddagger}$ \quad
  Feilong Tang$^{4}$ \quad
  Zhangquan Chen$^{5}$ \quad
  Xiang An$^{6}$ \\[2pt]
  Xiangru Chen$^{5}$ \quad
  Zheyu Yang$^{5}$ \quad
  Ziyong Feng$^{3}$ \quad
  Jiankang Deng$^{7}$ \quad
  Zhaoxiang Zhang$^{1,\dagger}$ \\[6pt]
  {\normalsize
    $^{1}$CASIA \quad
    $^{2}$USTC \quad
    $^{3}$Glint Lab \quad
    $^{4}$Monash University \quad
    $^{5}$Tsinghua University
  }\\[1pt]
  {\normalsize
    $^{6}$LMMs-Lab \quad
    $^{7}$MVP Lab
  }\\[3pt]
  {\small
    $^{*}$Equal contribution. \quad $^{\ddagger}$Project leader. \quad $^{\dagger}$Corresponding author.
  }
}

\begin{document}

\twocolumn[{%
\renewcommand\twocolumn[1][]{#1}%
\maketitle
\begin{center}
  \vspace{-1.8em}
  \centering
  \captionsetup{type=figure}
  \includegraphics[width=0.98\textwidth]{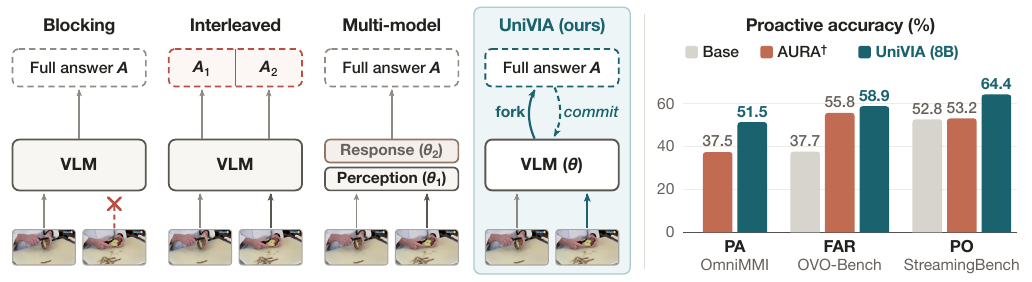}
  \captionof{figure}{\textbf{Streaming execution strategies and proactive accuracy.}
  \textbf{Left:} When a new frame arrives during generation, Blocking stalls the stream, Interleaved splits answer $A$ into chunks ($A_1, A_2$), and Multi-model separates perception ($\theta_1$) and response ($\theta_2$).
  \ours forks a branch from a single VLM ($\theta$) to generate the full answer while perception continues, then commits the answer back to the stream.
  \textbf{Right:} Proactive accuracy (\%) across OmniMMI (PA), OVO-Bench (FAR), and StreamingBench (PO); Base is Qwen3-VL-8B-Instruct, and $^\dagger$denotes AURA results reported under a different protocol.}
  \label{fig:univia-teaser}
  \vspace{0.2em}
\end{center}

}]

\begin{abstract}
Streaming video interaction requires a model to keep perceiving an evolving
video while deciding when to respond and generating complete answers. Existing
single-model approaches place perception and generation inside one sequence,
forcing a trade-off between blocking new frames until an answer ends and
splitting answers across interleaved frames in a way that breaks offline
complete-answer supervision, whereas multi-model systems split parameters across
roles. We present \ours, a unified video intelligence architecture that serves
offline video understanding and full-duplex streaming interaction with one
shared vision-language model by decoupling perception and generation in
execution state rather than in weights. At inference, an asynchronous
fork-and-commit mechanism keeps a persistent parent stream watching incoming
frames while each trigger forks a child stream over shared KV-cache pages to
decode a complete answer from a fixed causal snapshot and commit it back as
memory. To align training and data with this boundary, we build a causal
streaming pipeline with coarse-to-fine onset localization and prefix-only answer
generation, reorder offline video QA into question-first sequences (QVA), split
episodes into response-ended delayed-commit samples, and optimize sparse
triggers with a Segment-Balanced Focal Loss (\loss). Across StreamingBench,
OVO-Bench, OmniMMI, and eleven offline video metrics, our 8B model improves
over its base VLM on every comparable streaming metric and eight of eleven
offline metrics, while our 9B model ranks first among open-source models on
seven of ten streaming tasks and nine of eleven offline metrics. Meanwhile, asynchronous forking keeps
the added perception delay from answering within 63--94\,ms at 1\,FPS for
answers up to 1{,}024 tokens.
\end{abstract}

\section{Introduction}
\label{sec:introduction}

Vision-language models (VLMs) excel at offline video understanding, where the full video precedes a complete response~\cite{li2024llavaonevision,bai2025qwen3vl}. Interactive video assistants face a different regime: frames arrive continuously, and the model must decide when accumulated visual evidence warrants a response~\cite{lin2024streamingbench,niu2025ovo,wang2025omnimmi}. Both settings share the same goal of visual comprehension, yet streaming adds two coupled demands: deciding \emph{when} to respond from a partial prefix, and continuing to perceive incoming frames while answering.

Existing systems diverge on frames that arrive during generation (Figure~\ref{fig:univia-teaser}). Blocking pipelines finish the current answer before reading subsequent frames~\cite{chen2024videollm}, preserving complete-answer supervision but stalling perception and later triggers. Interleaved methods alternate incoming frames with answer chunks to keep watching~\cite{chen2025livecc,cui2026minicpmo45}, yet splitting each answer across steps disrupts turn boundaries and breaks compatibility with offline complete-answer training. Because both place perception and generation inside one evolving sequence, they force a trade-off between uninterrupted perception and complete-answer supervision. Multi-model systems avoid this conflict with separate modules~\cite{qian2025dispider,yao2026joyai}, but splitting parameters prevents offline understanding from directly transferring to online timing and answering. Resolving this tension requires one shared VLM whose execution state decouples perception from generation.

We present \textbf{\ours}, a unified video intelligence architecture built on this principle: one shared VLM handles offline video understanding directly and supports full-duplex streaming by evolving perception and answer generation in separate inference states. During streaming, our \emph{asynchronous fork-and-commit} mechanism runs a persistent \emph{parent} stream that processes incoming frames and emits $\langle\mathrm{silence}\rangle$ or $\langle\mathrm{response}\rangle$ tokens. Each trigger forks a \emph{child} stream from the fixed causal snapshot over shared KV-cache pages to decode a complete answer without blocking new frames, then commits the completed answer to the parent as textual memory. Anchoring each generation to a clean snapshot preserves continuous perception, unbroken answers, and full parameter sharing at once.

Achieving this unification requires both training and data to respect the same snapshot boundary. To align training with fork-and-commit (Section~\ref{sec:training_objectives}), we split each streaming episode at every trigger into \emph{response-ended} samples pairing the parent history with the child's complete answer, injecting earlier answers only after a simulated decoding delay so the parent learns to decide while prior generations remain in flight. To handle sparse triggers over long silent spans, our Segment-Balanced Focal Loss (\loss) balances silence and response supervision per segment while retaining standard cross-entropy on answers. At the data level (Section~\ref{sec:data}), raw streaming corpora contain coarse spans and full-video answers that leak future events. Our four-stage causal pipeline locates the earliest verified onset, regenerates each answer strictly from the observed prefix, and filters timing or leakage errors. Because offline and streaming now share complete-answer supervision, converting part of our offline corpus to question-first order (QVA) aligns offline context with proactive query arrival without extra timestamps.

Across StreamingBench, OVO-Bench, OmniMMI, and eleven offline metrics, \ours improves streaming interaction without eroding offline understanding. With Qwen3.5-9B, it ranks first among open-source models on seven of ten streaming tasks and nine of eleven offline metrics. With Qwen3-VL-8B, it outperforms its base model on every comparable streaming metric and eight of eleven offline metrics while keeping added perception delay at 63--94\,ms at 1\,FPS. Matched-budget ablations isolate each component: causal data refinement adds +21.5 PA and +10.4 PO over raw JoyAI data, flipping offline QA alone from VQA to QVA adds +5.5 PA and +2.4 PO while largely preserving offline accuracy, and forked generation outperforms interleaved chunking on every benchmark.

Our contributions are threefold:
\begin{itemize}
    \item \textbf{Asynchronous fork-and-commit architecture.} We unify offline understanding and full-duplex streaming in one shared VLM by decoupling a persistent perception parent from concurrent answer-generating children over shared KV-cache pages.
    \item \textbf{Inference-aligned unified training.} We introduce response-ended delayed-commit samples and a Segment-Balanced Focal Loss (\loss) to supervise sparse trigger timing alongside unbroken autoregressive answers.
    \item \textbf{Causal streaming data and QVA transfer.} We build a four-stage causal pipeline that removes trigger delay and future-information leakage, paired with question-first offline QA (QVA) that transfers offline supervision to proactive streaming without temporal labels.
\end{itemize}

\section{Related Work}
\label{sec:related-work}

\paragraph{Offline Video Understanding and Evidence Grounding.}
General video VLMs answer questions over complete
videos~\cite{chen2024internvl,li2024llavaonevision,an2025llavaonevision15,bai2025qwen25vl,bai2025qwen3vl,qwen2026qwen35},
while codec-native and compressed encoders cut visual token
cost~\cite{an2026llavaov2,yang2026magevl,li2026videochat3}.
Yet correct answers do not ensure visual grounding: VideoZeroBench shows models
often miss supporting frames~\cite{meng2026videozerobench}.
Open-o3-Video supervises explicit spatio-temporal
evidence~\cite{meng2026openo3video}, and Open-OmniCoach trains omni agents to
gather stronger evidence across turns~\cite{liu2026openomnicoach}.
These methods assume the full video precedes answering in video-first order.
Mixing offline QA directly into streaming
tuning~\cite{wang2025mmduet2,xia2025streaming} does not transfer automatically:
Streamo finds that offline QA lifts real-time perception on OVO-Bench yet hurts
forward active responding~\cite{xia2025streaming}.
\ours instead converts part of the offline corpus to question-first order to
match proactive streaming.

\paragraph{Streaming Video Understanding and Proactive Timing.}
StreamingBench, OVO-Bench, and OmniMMI extend video QA to real-time, backward,
and proactive
queries~\cite{lin2024streamingbench,niu2025ovo,wang2025omnimmi}.
To decide when accumulated frames warrant a reply, prior work either adds
decision heads, gates, or cue
matchers~\cite{wang2024mmduet,ding2025streammind,tian2026roma,yang2026magevl,zheng2026emgarde},
or predicts silence and response tokens in the language head via next-token
supervision~\cite{chen2024videollm,xia2025streaming,lu2026aura,li2026videochat3}
or multi-turn RL~\cite{wang2025mmduet2}; orthogonal work bounds long-stream
context via KV-cache compression, event memory, or recent
windows~\cite{zhang2024flashvstream,zeng2025streamforest,yao2025timechat,xu2025streamingvlm,zhang2026hermes,shen2026simplestream}.
Because silent steps dominate, VideoChat3 subsamples repeated
states~\cite{li2026videochat3}, Streamo applies focal and inverse-frequency
state weighting~\cite{xia2025streaming}, and AURA weights silence by the
inverse silent-turn count~\cite{lu2026aura}.
\ours keeps timing in the unmodified language head with per-segment
class-balanced focal weighting for each pending query.

\paragraph{Concurrent Perception and Full-Duplex Execution.}
Online models also differ on frames arriving during generation.
Blocking pipelines such as VideoLLM-online queue asynchronously encoded frames
until the preceding turn ends~\cite{chen2024videollm}, pausing subsequent
decisions.
Multi-component systems (e.g., Dispider and JoyAI-VL-Interaction) separate
perception, planning, or background reasoning from
answering~\cite{qian2025dispider,zhang2024omnilive,wang2025streambridge,yang2025streamagent,yao2026joyai},
but split parameters across roles.
Single-backbone interleaved methods (e.g., LiveCC and MiniCPM-o~4.5) alternate
frames with output words or time
slots~\cite{chen2025livecc,cui2026minicpmo45,tian2026roma,zhang2026aerorealtime},
while ViSpeak and MOSS-Video-Preview admit new frames mid-reply to interrupt or
revise output, with the latter routing video via
cross-attention~\cite{fu2025vispeak,wang2026mosspreview}; mid-reply updates aid
on-the-fly correction but fragment answers or alter decoder-only backbones.
Most closely, Speak While Watching decouples visual and text positions with
modified causal masks to overlap prefill and decoding under fixed wait-$K$
pacing~\cite{lin2026speakwatching}, while OmniMMI's M4 multiplexes new queries
via custom masks~\cite{wang2025omnimmi}.
\ours leaves standard causal attention intact: a parent stream shares KV pages
with asynchronous children that decode complete answers from fixed snapshots
and commit them upon completion.

\section{Method}
\label{sec:method}

\begin{figure*}[t]
  \centering
  \includegraphics[width=0.98\textwidth]{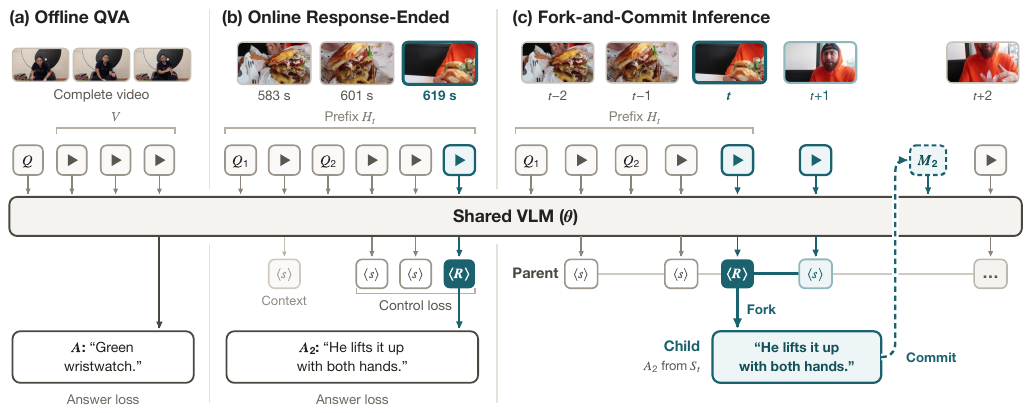}
  \caption{\textbf{Overview of UniVIA.} Offline training, online training, and streaming inference share one VLM with parameters $\theta$; $\langle s\rangle$ and $\langle R\rangle$ denote silence and response control tokens.
  \textbf{(a)~Offline QVA:} the question precedes the full video $V$, supervising the complete answer $A$ without timing tokens.
  \textbf{(b)~Online response-ended:} each sample terminates at the trigger for $Q_2$ (619\,s, with $Q_1$ pending), supervising control decisions from $Q_2$'s arrival through $\langle R\rangle$ alongside the complete answer $A_2$.
  \textbf{(c)~Fork-and-commit inference:} triggering $\langle R\rangle$ forks a child from the fixed snapshot $S_t$ to decode $A_2$ while the parent continues perceiving incoming frames ($t+1$), then commits the completed answer as memory $M_2$ ahead of the next frame ($t+2$).}
  \label{fig:univia-overview}
\end{figure*}

\ours keeps a single shared vision-language model $\theta$ watching incoming frames while writing complete, unbroken answers (Figure~\ref{fig:univia-overview}), pairing asynchronous fork-and-commit inference (Section~\ref{sec:async_fork_commit}) with matched response-ended training (Section~\ref{sec:training_objectives}) over causally constructed data (Section~\ref{sec:data}).

\subsection{Streaming Setup}
\label{sec:preliminaries}

Let $H_t$ denote the streaming context at step $t$, comprising visual frames, user queries, committed memories, and prior control tokens (one frame per step at our default 1\,FPS rate, or multiple packed frames at higher rates). Using its unmodified language modeling head, with no extra classifier or adapter, the model emits one vocabulary control token at each step:
\begin{equation}
    d_t \sim p_\theta(d \mid H_t),
    \quad d_t \in \{\mathrm{silence},\mathrm{response}\}.
    \label{eq:streaming_decision}
\end{equation}
A $\mathrm{response}$ decision triggers autoregressive decoding of a complete answer $A_t$. The core challenge is sustaining perception on new frames while that answer is being written, without stalling the stream, fragmenting replies, or splitting weights across separate models.

\subsection{Asynchronous Fork-and-Commit}
\label{sec:async_fork_commit}

\ours separates perception and response generation into distinct inference states under one shared parameter set $\theta$ (Algorithm~\ref{alg:fork_commit}). A persistent \emph{parent} stream tracks incoming frames and emits control decisions, while each trigger spawns a transient \emph{child} stream from the current causal snapshot to decode a complete answer (Figure~\ref{fig:univia-overview}c).

\paragraph{Parent stream.}
At each step $t$, the parent appends only the newly arrived inputs (committed memories, new user queries, and the incoming frame) to $H_t$, then decodes a single control token $d_t$ via Equation~\ref{eq:streaming_decision}. Because the parent never generates answer tokens, each parent step decodes only one control token regardless of answer length.

\begin{algorithm}[t]
  \caption{Asynchronous fork-and-commit inference}
  \label{alg:fork_commit}
  \footnotesize
  \noindent\textbf{Input:} shared parameters $\theta$; video stream with user queries\par\vspace{1pt}
  \begin{enumerate}[label=\scriptsize\arabic*:,leftmargin=1.5em,labelwidth=1.0em,labelsep=0.5em,align=right,itemsep=1pt,topsep=1pt,parsep=0pt]
    \item $H \gets \varnothing$;\quad $\text{queue} \gets \varnothing$ \hfill$\triangleright$ persistent parent state
    \item \textbf{for} step $t = 1, 2, \ldots$ \textbf{do}
    \item \leavevmode\hspace*{0.9em}$M \gets$ drain $\text{queue}$ in completion order
    \item \leavevmode\hspace*{0.9em}$H \gets H \oplus (M, \text{new queries}, \text{frame}_t)$ \hfill$\triangleright$ prefill delta
    \item \leavevmode\hspace*{0.9em}$d_t \sim p_\theta(d \mid H)$;\quad $H \gets H \oplus d_t$
    \item \leavevmode\hspace*{0.9em}\textbf{if} $d_t = \mathrm{response}$ \textbf{then}
    \item \leavevmode\hspace*{1.8em}$S_t \gets H$ \hfill$\triangleright$ share causal KV prefix
    \item \leavevmode\hspace*{1.8em}spawn \textsc{Child}$(S_t)$ asynchronously \hfill$\triangleright$ non-blocking
  \end{enumerate}
  \vspace{2pt}\noindent\textbf{procedure} \textsc{Child}$(S_t)$\par\vspace{1pt}
  \begin{enumerate}[resume,label=\scriptsize\arabic*:,leftmargin=1.5em,labelwidth=1.0em,labelsep=0.5em,align=right,itemsep=1pt,topsep=0pt,parsep=0pt]
    \item \leavevmode\hspace*{0.9em}decode answer $A_t$ via $a_j \sim p_\theta(a \mid S_t, a_{<j})$
    \item \leavevmode\hspace*{0.9em}push $A_t$ to $\text{queue}$ \hfill$\triangleright$ commit before next frame
  \end{enumerate}
\end{algorithm}

\paragraph{Fork.}
Whenever the parent emits $\langle\mathrm{response}\rangle$ at step $t$, it forks a child from the fixed snapshot $S_t = H_t \oplus \langle\mathrm{response}\rangle$ and moves immediately to step $t+1$. Both streams then evolve under $\theta$:
\begin{equation}
    \begin{aligned}
        \text{Parent:}\quad
        d_{t'} &\sim p_\theta(d \mid H_{t'}), \quad t' > t,\\
        \text{Child:}\quad
        a_j &\sim p_\theta(a \mid S_t, a_{<j}).
    \end{aligned}
    \label{eq:forked_streams}
\end{equation}
Because attention is causal, the keys and values of $H_t$ never change as later frames arrive. Under paged KV-cache prefix sharing~\cite{kwon2023vllm}, each child references the physical KV pages of $S_t$ without re-encoding history and allocates fresh memory only for its own answer tokens rather than scaling with video length, allowing multiple children to decode concurrently.

Control tokens carry no synthetic query IDs: emitting $\langle\mathrm{response}\rangle$ signals that a pending query is ready, and the child resolves which query to answer from the timestamped dialogue and committed memories in $S_t$. Freezing $S_t$ at step $t$ prevents later frames from leaking into the reply and anchors every answer to a clean observation boundary that matches training.

\paragraph{Commit.}
When a child finishes, its complete answer enters a commit queue. Before the next parent step, all newly completed answers are drained in completion order and inserted as textual memory $M$ ahead of the incoming frame. These memories inform later decisions and pass automatically to future children through their snapshots. The parent never observes partial text: each answer is either absent or present in full, and concurrent replies may finish out of query order.

\paragraph{Offline mode.}
Offline video understanding runs as a direct single-pass prefill and decode over the full video and query with the same weights $\theta$, using neither control tokens nor forking. Long-session context rolling, user interruption handling, and optional token-gated modes (e.g., live captioning) follow directly on the parent stream without disturbing active children (Appendix~\ref{app:data_construction}).

\subsection{Unified Training}
\label{sec:training_objectives}

To train a single model for both modes without losing offline ability, training sequences must reproduce the exact parent and child states of fork-and-commit inference (Figure~\ref{fig:univia-overview}a--b) while balancing sparse trigger supervision against answer tokens. We next define the response-ended sequence structure and control objective, and detail how the underlying causal streaming and question-first offline data are constructed in Section~\ref{sec:data}.

\paragraph{Response-ended streaming samples.}
Given a causally grounded streaming episode with timestamped responses $\{(\tau_k, A_k)\}$ (Section~\ref{sec:data}), splitting the interaction at every response yields one training sequence ending in the complete answer $A_k$ right after $\tau_k$ (Figure~\ref{fig:univia-overview}b). Earlier answers are omitted at their trigger steps and injected later as committed memory $M$ after a length-dependent simulated delay with random jitter (Appendix~\ref{app:data_construction}), staying absent if that simulated commit falls after $\tau_k$.

Each sequence aligns both streams of Equation~\ref{eq:forked_streams} with inference in one pass. Every control decision sees the parent history of frames, queries, delayed memories, and prior $\langle\mathrm{response}\rangle$ tokens, which stay visible across the simulated decoding window so the model learns not to double-trigger while a reply is underway. Meanwhile, $A_k$ conditions on the forked snapshot $S_{\tau_k} = H_{\tau_k} \oplus \langle\mathrm{response}\rangle$, with offline QVA acting as the control-free special case.

\begin{figure*}[t]
  \centering
  \includegraphics[width=\textwidth]{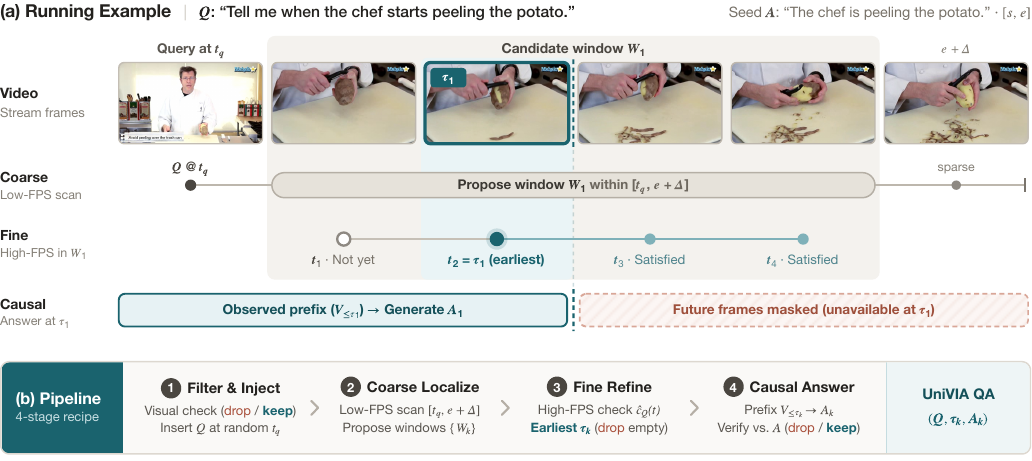}
  \caption{\textbf{Timestamped streaming data construction.}
  \textbf{(a)~Running example:} one video clip aligned across all four stages, from random query insertion at $t_q$ and coarse candidate window $W_1$ to the earliest verified onset $\tau_1 = t_2$ and causal prefix split ($V_{\le \tau_1}$ vs.\ masked future frames).
  \textbf{(b)~Construction pipeline:} seed examples are filtered for visual consistency, scanned coarsely over $[t_q, e+\Delta]$ to propose windows $\{W_k\}$, refined at higher frame rate to pinpoint $\tau_k$, and answered strictly from the observed prefix before consistency and leakage verification.}
  \label{fig:data-pipeline}
\end{figure*}

\paragraph{Segment-Balanced Focal Loss (\loss).}
For response $k$ triggered at $\tau_k$, we define its supervision window $\mathcal{W}_k$ from its query's arrival, or the step after the preceding response to that same query, through $\tau_k$. Supervising control tokens only inside this final segment $\mathcal{W}_k$ (last-segment selection) ensures single-query multi-response episodes train each control step once rather than oversampling early turns, while overlapping windows of concurrent queries keep their ground-truth labels. With ground-truth control target $d_t^* \in \{\mathrm{silence}, \mathrm{response}\}$, \loss combines per-segment class balancing with focal weighting~\cite{lin2017focal} on $\mathcal{W}_k$ and standard unweighted cross-entropy on answer tokens:
\begin{equation}
    \begin{aligned}
        &\mathcal{L}_{\mathrm{SBFL}}
        = -\frac{1}{|\mathcal{W}_k| + |A_k|} \\
        &\;\times\Bigg[
            \sum_{t \in \mathcal{W}_k} \alpha_{d_t^*} (1 - p_t)^{\gamma} \log p_t
            + \sum_{j=1}^{|A_k|} \log p_{k,j}
        \Bigg].
    \end{aligned}
    \label{eq:sbl}
\end{equation}
Here $p_t = p_\theta(d_t^* \mid H_t)$ is the probability of $d_t^*$, $p_{k,j}$ is the probability of the $j$-th token of $A_k$ given $S_{\tau_k}$ and preceding answer tokens, and $\gamma = 2$. We set $\alpha_c = |\mathcal{W}_k| / (2 n_c)$ when both classes appear in $\mathcal{W}_k$ (with $n_c$ counting class-$c$ targets), and $\alpha_c = 1$ for single-class windows, while answer and offline tokens retain weight $1$. Scaling class weights by $|\mathcal{W}_k|$ keeps sparse response decisions balanced against both abundant silence and long answers. Focal weighting then down-weights clear silent steps and focuses gradient updates near the ambiguous trigger boundary.

\section{Causal Training Data Construction}
\label{sec:data}

Unified training requires supervision that matches the causal boundaries of streaming inference without degrading offline video understanding. Raw timestamped video-QA and narration corpora rarely satisfy streaming causality: annotated spans are often coarse, and answers written from full-video context frequently leak future events. Conversely, standard offline video-QA corpora provide rich visual semantics but place the video before the question, opposite to proactive arrival order. We address both mismatches through a four-stage causal streaming pipeline and question-first offline serialization.

\subsection{Timestamped Streaming Data}
\label{sec:streaming_data}

We unify proactive QA and continuous live narration into timestamped episodes grounded strictly in the observed prefix. Figure~\ref{fig:data-pipeline} illustrates the four-stage construction pipeline on a running example.

\paragraph{Filtering and query injection.}
Starting from seed video-QA examples $(V, Q, A)$ with coarse temporal intervals $[s, e]$, an auxiliary VLM checks whether the seed answer is visually supported within $[s, e]$ and discards unsupported or uncertain examples. For each retained example, we insert the query $Q$ at a random prior timestamp $t_q \le s$, defining a forward search range $[t_q, e + \Delta]$ with a fixed margin $\Delta$ beyond the seed interval.

\paragraph{Coarse-to-fine onset localization.}
The auxiliary VLM first scans $[t_q, e + \Delta]$ at a low frame rate to propose candidate response windows $\{W_k\}_{k=1}^{K}$ that likely contain the target event onset. Each candidate window $W_k$ is then re-examined at a higher frame rate over sampled timestamps $\mathcal{T}_k$. Let $\hat{c}_Q(t) \in \{0, 1\}$ denote the model's judgment of whether the query's response condition is satisfied at time $t$. We define the response timestamp as the earliest verified sampled time:
\begin{equation}
    \tau_k = \min\left\{
        t \in \mathcal{T}_k \mid \hat{c}_Q(t) = 1
    \right\}.
    \label{eq:response_localization}
\end{equation}
Candidate windows with no verified response time are discarded. Pinpointing the earliest satisfied frame avoids late-trigger bias when an event persists across consecutive frames (e.g., $\tau_1 = t_2$ in Figure~\ref{fig:data-pipeline}a).

\paragraph{Causal answer generation and verification.}
At each retained timestamp $\tau_k$, an auxiliary VLM regenerates the complete answer $A_k$ from the query $Q$ and only the observed video prefix $V_{\le \tau_k}$, masking all future frames beyond $\tau_k$. Finally, a model-based consistency check compares the generated episode against the seed answer $A$ and rejects interactions with mismatched conditions, inaccurate timing or response counts, or future-information leakage, producing verified streaming tuples $(Q, \tau_k, A_k)$. Figure~\ref{fig:data} (Appendix~\ref{app:data_construction}) shows a resulting multi-query training interaction with delayed memory commits.

\subsection{Question-First Offline QA and Corpus Mixture}
\label{sec:qva_and_mixture}

\paragraph{Question-first offline QA (QVA).}
In proactive streaming, the user poses a query before visual evidence arrives, producing a question-first sequence $(Q, V, A)$. Standard offline video QA instead uses video-first ordering $(V, Q, A)$, and pretrained offline priors do not automatically transfer across this order flip (Section~\ref{sec:ablation}). Converting offline video-QA samples into $(Q, V, A)$ preserves the original question, video, and complete answer while matching proactive arrival order without additional temporal annotation. Retaining standard $(V, Q, A)$ data alongside QVA preserves conventional offline video-first understanding.

\paragraph{Corpus sources and mixture.}
We assemble the streaming corpus from three sources: the JoyAI event-grounding dataset~\cite{yao2026joyai} (processed through the four-stage pipeline above to yield roughly 270K refined samples), TimeLens2, and in-house streaming QA and live narration data. Measured by input tokens, the unified SFT mixture comprises 35\% streaming interaction data (refined JoyAI event grounding 8.9\%, in-house streaming QA 8.8\%, streaming narration 16.3\%, and TimeLens2 1.1\%), 36\% standard offline VQA (images 22.5\% and videos 13.6\%), and 29\% question-first offline QVA. Controlled ablations in Table~\ref{tab:data_ablation} confirm that both causal refinement over raw JoyAI data (+21.5 PA, +10.4 PO) and QVA ordering (+5.5 PA, +2.4 PO) improve proactive streaming while preserving offline accuracy.

\section{Experiments}
\label{sec:experiments}

\begin{table*}[t]
  \caption{\textbf{Streaming benchmark results} (accuracy, \%). Higher scores are better.
  Tasks are grouped by protocol: \emph{real-time} tasks are answerable from content available at query time,
  \emph{backward} tasks need earlier content or interaction history, and \emph{proactive} tasks require waiting for future evidence.
  Sources: SB = StreamingBench (RTVU: Real-Time Visual Understanding, OSU: Omni-Source,
  MCU: Misleading-Context, ACU: Anomalous-Context, SQA: Sequential QA, PO: Proactive Output),
  OVO = OVO-Bench (RTVP: Real-Time Visual Perception, BT: Backward Tracing, FAR: Forward Active Responding),
  OMMI = OmniMMI (PA: Proactive Alerting); scores are not averaged across benchmarks.
  Proprietary models (gray) are for reference; \textbf{bold} and \underline{underline} mark the best and second best among the remaining models.
  -- denotes unavailable results. Per-task results are in Appendix~\ref{app:streaming_full}.}
  \label{tab:streaming_main}
  \centering
  \footnotesize
  \setlength{\tabcolsep}{6.0pt}
  \renewcommand{\arraystretch}{1.04}
  \newcommand{\src}[1]{{\scriptsize\textcolor{black!50}{#1}}}
  \newcommand{\grp}[1]{\multicolumn{11}{@{}l}{\textit{\textcolor{black!60}{#1}}}}
  \newcommand{\gr}[1]{\textcolor{black!45}{#1}}
  \begin{tabular}{@{}l *{5}{c} >{\hspace{6pt}}c c >{\hspace{6pt}}c *{2}{c}@{}}
    \toprule
    & \multicolumn{5}{c}{\textbf{Real-time}} & \multicolumn{2}{>{\hspace{6pt}}c}{\textbf{Backward}} & \multicolumn{3}{>{\hspace{6pt}}c@{}}{\textbf{Proactive}} \\
    \cmidrule(lr){2-6} \cmidrule(lr){7-8} \cmidrule(l){9-11}
    \textbf{Method} & RTVU & OSU & MCU & ACU & RTVP & SQA & BT & PA & FAR & PO \\[-2pt]
    & \src{SB} & \src{SB} & \src{SB} & \src{SB} & \src{OVO} & \src{SB} & \src{OVO} & \src{OMMI} & \src{OVO} & \src{SB} \\
    \midrule
    \grp{Proprietary models} \\
    \gr{GPT-4o}         & \gr{73.3} & \gr{44.5} & \gr{38.4} & \gr{41.2} & \gr{64.5} & \gr{32.8} & \gr{60.8} & \gr{--} & \gr{53.4} & \gr{56.9} \\
    \gr{Gemini-1.5-Pro} & \gr{75.7} & \gr{60.2} & \gr{40.7} & \gr{51.4} & \gr{69.3} & \gr{54.8} & \gr{62.5} & \gr{--} & \gr{57.2} & \gr{45.1} \\
    \midrule
    \grp{Open-source models} \\
    StreamAgent       & 74.3 & 36.3 & 30.3 & 39.7 & 61.3 & 39.6 & 41.7 & -- & 45.4 & 28.9 \\
    Streamo-7B        & --   & --   & --   & --   & 67.4 & --   & 49.2 & -- & \underline{57.0} & -- \\
    ViSpeak           & 70.4 & 61.6 & 36.4 & 49.2 & 66.3 & 39.2 & 57.5 & -- & 54.3 & 50.8 \\
    MiniCPM-o-4.5     & 78.2 & 42.1 & 35.2 & 44.0 & 67.3 & 51.2 & 55.9 & -- & 55.9 & 47.6 \\
    Qwen3-VL-8B-Inst. & 74.1 & 41.9 & 30.0 & 38.4 & 61.6 & 38.0 & 41.0 & -- & 37.7 & 52.8 \\
    JoyAI-VL-Int. & \underline{83.2} & 53.7 & 37.2 & 51.6 & 76.4 & 53.6 & 53.3 & 13.5 & 54.6 & 39.6 \\
    AURA              & \underline{83.2} & 62.0 & \underline{54.8} & \textbf{70.8} & \underline{79.8} & \underline{57.2} & \underline{60.4} & 37.5 & 55.8 & 53.2 \\
    \midrule
    \rowcolor{oursgreen!9}
    \ours{} (Qwen3-VL-8B) & 82.9 & \underline{62.1} & 51.2 & 68.4 & \textbf{80.8} & \textbf{60.0} & \underline{60.4} & \underline{51.5} & \textbf{58.9} & \underline{64.4} \\
    \rowcolor{oursgreen!9}
    \ours{} (Qwen3.5-9B)  & \textbf{83.4} & \textbf{67.3} & \textbf{63.6} & \underline{68.8} & 79.3 & \textbf{60.0} & \textbf{62.3} & \textbf{58.0} & 56.3 & \textbf{70.0} \\
    \bottomrule
  \end{tabular}
\end{table*}

\subsection{Implementation Details}
\label{sec:impl}

\paragraph{Training.}
We fine-tune all parameters (vision encoder, projector, and language model) on the unified corpus from Section~\ref{sec:data}; optimization hyperparameters and the simulated commit-delay schedule are detailed in Appendix~\ref{app:data_construction}. Training takes about 58 hours on 64 A800 GPUs for \ours (Qwen3-VL-8B) and 49 hours on 96 A800 GPUs for \ours (Qwen3.5-9B).

\paragraph{Evaluation settings.}
Under Algorithm~\ref{alg:fork_commit} at 1\,FPS, each response timestamp is recorded when the parent emits $\langle\mathrm{response}\rangle$, and content is scored on the completed child output under greedy decoding. For our models (100K-pixel budget), PA marks a response correct when the first trigger falls inside the annotated window over the full history, and PO requires triggering within $\le 2$\,s of the target timestamp with the expected content given 5\,s of pre-query context. Table~\ref{tab:streaming_main} lists AURA under its reported protocol, while Table~\ref{tab:aura_cross} (Appendix~\ref{app:ablation_settings}) adds a matched bi-directional check on PA. JoyAI-VL-Interaction~\cite{yao2026joyai} settings are detailed in Appendix~\ref{app:joyai_settings}.

\subsection{Streaming Interaction}
\label{sec:exp_streaming}

Table~\ref{tab:streaming_main} compares \ours with proprietary and
open-source streaming models on real-time, backward, and proactive tasks from
StreamingBench, OVO-Bench, and OmniMMI; per-task results for StreamingBench
and OVO-Bench appear in
Tables~\ref{tab:streamingbench} and~\ref{tab:ovobench}
(Appendix~\ref{app:streaming_full}). Over its Qwen3-VL-8B-Instruct base, \ours (Qwen3-VL-8B) improves every evaluated metric by +8.8 to +30.0 points, outperforms all
open-source baselines on six of the ten tasks, and ties AURA on BT. The largest
margins appear on proactive tasks: on PA and PO, it reaches 51.5 and 64.4,
compared with 37.5 and 53.2 for AURA on the same Qwen3-VL-8B
backbone (Table~\ref{tab:aura_cross} in Appendix~\ref{app:ablation_settings} checks PA under both protocols).

Compared with JoyAI-VL-Interaction, \ours (Qwen3-VL-8B) improves PA and PO
by 38.0 and 24.8 percentage points (51.5 vs.\ 13.5 and 64.4 vs.\ 39.6), and
the backward tasks SQA and BT by 6.4 and 7.1 points. All controlled comparisons use Qwen3-VL-8B; swapping in Qwen3.5-9B raises seven of the ten tasks further,
including PA (58.0) and PO (70.0), showing that the recipe transfers
to a newer backbone. Qualitative examples are shown in Appendix~\ref{app:qualitative}.

\subsection{Offline Video Understanding}
\label{sec:exp_offline}

\begin{table*}[t]
  \caption{\textbf{Offline video understanding} (\%). We evaluate all models
  under the same frame and pixel settings (Appendix~\ref{app:offline_full}).
  VideoMME is averaged over the short, medium, and long splits, without (w/o)
  and with (w/) subtitles; VideoMME-v2 is reported without subtitles as
  score and accuracy; VideoMMMU reports the perception (Perc.), comprehension
  (Comp.), and adaptation (Adapt.) tracks; TimeLens reports mIoU on Charades
  (Cha.), ActivityNet (ANet), and QVHighlights (QVH). LVB.: LVBench. \textbf{Bold} and
  \underline{underline} mark the best and second best.
  $^\dagger$At most 64 frames. $^\ddagger$At most 448 frames.}
  \label{tab:offline_video}
  \centering
  \footnotesize
  \setlength{\tabcolsep}{4.8pt}
  \renewcommand{\arraystretch}{1.04}
  \begin{tabular}{@{}l cc c cc ccc ccc@{}}
    \toprule
    & \multicolumn{2}{c}{\textbf{VideoMME}} & \textbf{LVB.} & \multicolumn{2}{c}{\textbf{VideoMME-v2}} & \multicolumn{3}{c}{\textbf{VideoMMMU}} & \multicolumn{3}{c}{\textbf{TimeLens}} \\
    \cmidrule(lr){2-3} \cmidrule(lr){4-4} \cmidrule(lr){5-6} \cmidrule(lr){7-9} \cmidrule(l){10-12}
    \textbf{Method} & w/o & w/ & Acc. & Score & Acc. & Perc. & Comp. & Adapt. & Cha. & ANet & QVH \\
    \midrule
    \multicolumn{12}{@{}l}{\textit{\textcolor{black!60}{Base models}}} \\
    Qwen2.5-VL-7B-Inst. & 65.9 & 71.2 & 44.1 & 10.1 & 24.2 & 57.0 & 46.7 & 28.0 & 34.1 & 26.9 & 28.9 \\
    Qwen3-VL-8B-Inst. & 70.3 & 76.5 & \underline{53.6} & 13.6 & 29.3 & 70.3 & \textbf{62.0} & 34.7 & 43.0 & 41.3 & 56.0 \\
    \midrule
    \multicolumn{12}{@{}l}{\textit{\textcolor{black!60}{Streaming models}}} \\
    MiniCPM-o-4.5$^\dagger$ & 68.4 & 71.4 & 42.7 & 12.0 & 28.0 & 47.3 & 27.0 & 25.3 & 7.4 & 9.3 & 8.1 \\
    ViSpeak$^\ddagger$ & 62.0 & 67.5 & 42.0 & 8.1 & 21.6 & 46.3 & 39.3 & 34.0 & 8.7 & 3.8 & 3.4 \\
    JoyAI-VL-Int. & 70.1 & 76.5 & 49.9 & 12.3 & 28.2 & 61.7 & 51.7 & 37.0 & \underline{43.7} & 44.4 & 59.8 \\
    AURA & 68.5 & 74.9 & 51.5 & 11.9 & 27.8 & \textbf{78.7} & 51.0 & 35.7 & 36.4 & 27.9 & 38.3 \\
    \midrule
    \rowcolor{oursgreen!9}
    \ours{} (Qwen3-VL-8B) & \underline{71.5} & \underline{77.1} & 52.7 & \underline{17.0} & \underline{34.1} & \underline{78.3} & \underline{55.3} & \underline{38.3} & 41.2 & \underline{45.6} & \underline{62.1} \\
    \rowcolor{oursgreen!9}
    \ours{} (Qwen3.5-9B) & \textbf{73.0} & \textbf{78.3} & \textbf{56.6} & \textbf{18.3} & \textbf{36.3} & 75.3 & 51.7 & \textbf{42.7} & \textbf{44.9} & \textbf{49.3} & \textbf{65.3} \\
    \bottomrule
  \end{tabular}
\end{table*}

Table~\ref{tab:offline_video} evaluates offline video understanding under unified frame and pixel settings (full breakdown in Appendix~\ref{app:offline_full}). Relative to its Qwen3-VL-8B-Instruct base, \ours (Qwen3-VL-8B) improves on eight of the eleven metrics, including VideoMME without and with subtitles ($+1.2$ and $+0.6$), VideoMME-v2 accuracy ($+4.8$), VideoMMMU perception ($+8.0$), and TimeLens QVHighlights ($+6.1$ mIoU), while trailing on LVBench ($-0.9$), TimeLens Charades ($-1.8$), and VideoMMMU comprehension ($-6.7$).
Compared with AURA on the same backbone, \ours (Qwen3-VL-8B) leads on ten of the eleven metrics and trails only on VideoMMMU perception (78.3 vs.\ 78.7); the largest gaps appear on temporal grounding, reaching 45.6 and 62.1 mIoU on TimeLens ActivityNet and QVHighlights against 27.9 and 38.3 for AURA. With Qwen3.5-9B, \ours leads all evaluated models on nine of the eleven metrics.

\subsection{Ablation Studies}
\label{sec:ablation}

All ablations fine-tune Qwen3-VL-8B under controlled training recipes; detailed
budgets and evaluation settings are listed in Appendix~\ref{app:ablation_settings}.

\begin{table*}[t]
  \centering
  \caption{\textbf{Core ablation studies} (\%; Qwen3-VL-8B).
  \textbf{(a)}~Training data: Streaming PA/PO and Offline VideoMME (w/o and w/ subtitles) and LVBench.
  \textbf{(b)}~Control loss: $1/N$ denotes AURA weighting~\cite{lu2026aura} scaled by $\lambda$ (weight $2\lambda$ vs.\ $|A_k|$).
  \textbf{(c)}~Continuous forked generation vs.\ interleaved chunking; LiveSports-3K CC reports win rate vs.\ GPT-4o.
  \textbf{Bold}: best.}
  \vspace{-2pt}
  \captionsetup[subtable]{labelformat=parens,labelsep=space,position=top,skip=3pt,font=footnotesize,labelfont=bf,textfont=bf}
  \footnotesize
  \renewcommand{\arraystretch}{1.04}
  \begin{subtable}[t]{0.389\textwidth}
    \centering
    \subcaption{Training data}
    \label{tab:data_ablation}
    \setlength{\tabcolsep}{3.8pt}
    \begin{tabular}{c@{\hspace{4pt}}l cc >{\hspace{3pt}}c cc}
      \toprule
      & & \multicolumn{2}{c}{\textbf{Streaming}} & \multicolumn{3}{>{\hspace{3pt}}c}{\textbf{Offline}} \\
      \cmidrule(lr){3-4} \cmidrule(l{5pt}r){5-7}
      \multicolumn{2}{l}{\textbf{Variant}} & PA & PO & \multicolumn{2}{>{\hspace{3pt}}c}{VideoMME} & LVB. \\
      & & {\scriptsize\textcolor{black!50}{OMMI}} & {\scriptsize\textcolor{black!50}{SB}}
        & {\scriptsize w/o} & {\scriptsize w/} & \\
      \midrule
      \rowcolor{oursgreen!9}
      (a) & Full recipe    & \textbf{42.5} & \textbf{21.2} & 70.3 & 75.7 & 52.1 \\
      (b) & w/ JoyAI data  & 21.0 & 10.8 & 69.1 & 73.2 & 50.1 \\
      (c) & w/ VQA order   & 37.0 & 18.8 & 70.1 & \textbf{77.0} & \textbf{53.1} \\
      (d) & Offline only   & --   & --   & \textbf{71.1} & 76.0 & 52.8 \\
      (e) & Streaming only & 36.3 & 18.1 & 66.8 & 72.4 & 48.5 \\
      \bottomrule
    \end{tabular}
  \end{subtable}\hfill
  \begin{subtable}[t]{0.225\textwidth}
    \centering
    \subcaption{Control loss}
    \label{tab:loss_ablation}
    \setlength{\tabcolsep}{4.8pt}
    \begin{tabular}{lcc}
      \toprule
      & \multicolumn{2}{c}{\textbf{Proactive}} \\
      \cmidrule(lr){2-3}
      \textbf{Loss setting} & PA & PO \\
      \midrule
      $1/N$ ($\lambda=1$)     & 15.5 & 8.4  \\
      $1/N$ ($\lambda=4$)     & 19.6 & 10.3 \\
      $1/N$ ($\lambda=8$)     & 21.8 & 11.3 \\
      $1/N$ ($\lambda=16$)    & 19.4 & 9.8  \\
      w/o last-segment        & 31.7 & 13.6 \\
      \rowcolor{oursgreen!9}
      \loss (Ours)            & \textbf{42.5} & \textbf{21.2} \\
      \bottomrule
    \end{tabular}
  \end{subtable}\hfill
  \begin{subtable}[t]{0.292\textwidth}
    \centering
    \subcaption{Fork vs.\ chunking}
    \label{tab:fork_vs_chunk}
    \setlength{\tabcolsep}{4.8pt}
    \begin{tabular}{lcc}
      \toprule
      & \multicolumn{2}{c}{\textbf{Generation}} \\
      \cmidrule(lr){2-3}
      \textbf{Benchmark} & Interleaved & Fork \\
      \midrule
      OmniMMI PA        & 39.5 & \textbf{43.0} \\
      StreamingBench PO & 14.8 & \textbf{22.0} \\
      LiveSports-3K CC  & 40.8 & \textbf{48.6} \\
      OVO-Bench All     & 60.0 & \textbf{60.8} \\
      OVO-Bench RTVP    & 77.8 & \textbf{79.9} \\
      VideoMME          & 62.7 & \textbf{63.3} \\
      \bottomrule
    \end{tabular}
  \end{subtable}
\end{table*}

\paragraph{Training data.}
\label{sec:data_ablation}
On VideoMME without subtitles (default base-model setting), simply placing the question before the video drops Qwen3-VL-8B-Instruct by 12.3 points (71.5 to 59.2, mostly on medium and long videos), confirming that pretrained offline priors do not automatically transfer to question-first order. Table~\ref{tab:data_ablation} tests four controlled ablations against the full recipe (a). Adding question-first offline QA to streaming-only training (a vs.\ e) raises proactive streaming by +6.2 PA and +3.1 PO (36.3 to 42.5 and 18.1 to 21.2) while lifting VideoMME and LVBench by +3.3 to +3.6 points. Keeping the exact same offline QA in video-first VQA order (c vs.\ e) restores offline accuracy (66.8 to 70.1 on VideoMME w/o) but adds only +0.7 PA and +0.7 PO. Flipping VQA to QVA alone (a vs.\ c) accounts for +5.5 PA and +2.4 PO while shifting VideoMME w/o by just 0.2 points. Across offline benchmarks, the unified recipe stays within 0.3--0.8 points of offline-only training (d), which never emits silence tokens. Finally, replacing our causal streaming data with the original JoyAI data (b) drops PA by 21.5 and PO by 10.4 points.

\paragraph{Loss.}
\label{sec:loss_ablation}
Table~\ref{tab:loss_ablation} compares \loss against AURA's $1/N$ silence weighting~\cite{lu2026aura} on the same segments $\mathcal{W}_k$ across $\lambda\in\{1,4,8,16\}$. Tuning $\lambda$ lifts $1/N$ from 15.5 PA / 8.4 PO at $\lambda=1$ to a peak of 21.8 / 11.3 at $\lambda=8$ before degrading at $\lambda=16$; \loss reaches 42.5 PA and 21.2 PO, outperforming the best-tuned $1/N$ baseline by +20.7 PA and +9.9 PO. Because $1/N$ caps total silence weight at $1$, control tokens receive a small share of the gradient against long answers, and a fixed global $\lambda$ cannot adapt across varying segment lengths, whereas \loss scales balanced control weight with $|\mathcal{W}_k|$ and focuses updates near boundary frames via focal weighting. Meanwhile, removing last-segment selection supervises early segments repeatedly across split multi-response samples, skewing timing updates toward earlier turns and dropping PA by 10.8 points and PO by 7.6 points.

\begin{figure}[t]
  \centering
  \includegraphics[width=0.86\linewidth]{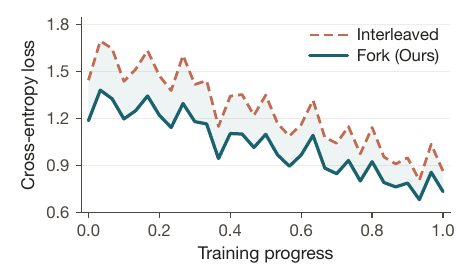}
  \caption{\textbf{Training loss} on identical streaming batches.}
  \label{fig:chunk_loss}
\end{figure}

\paragraph{Continuous snapshot generation vs.\ interleaved chunking.}
\label{sec:chunk_ablation}
To isolate complete-answer generation from chunked interleaving, we train two
paired Qwen3-VL-8B models on the same streaming events, delayed memories, and
supervised tokens, differing only in whether each answer is generated
continuously from a forked snapshot or split into dynamic token chunks
interleaved with incoming frames (Appendix~\ref{app:ablation_settings}).
Table~\ref{tab:fork_vs_chunk} and Figure~\ref{fig:chunk_loss} compare both
models across proactive alerting, live commentary, and video QA.
\begin{figure*}[t]
  \centering
  \includegraphics[width=0.90\textwidth]{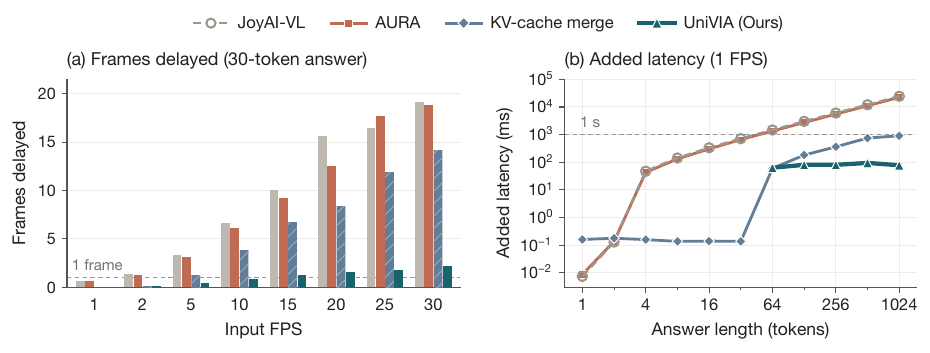}
  \caption{\textbf{Perception delay while answering}
  (single A800 GPU).
  \textbf{(a)} Frames delayed at 30 tokens.
  \textbf{(b)} Added latency at 1\,FPS; \ours stays at 63--94\,ms when generation overlaps incoming frames ($\ge 64$ tokens).}
  \label{fig:latency}
\end{figure*}
Forked
generation leads on every benchmark, improving OmniMMI PA (+3.5),
StreamingBench PO (+7.2), LiveSports-3K CC win rate against
GPT-4o~\cite{chen2025livecc} (+7.8, from 40.8\% to 48.6\%), OVO-Bench
(+0.8 All, +2.1 RTVP), and VideoMME (+0.6, within 0.1 points of the
63.4 base model). In direct blind comparison on LiveSports-3K CC, forked
generation wins 61.9\% of head-to-head evaluations; fragmenting responses
across incoming frames disrupts turn boundaries, dropping clean termination
from 96.6\% to 79.7\% and increasing abnormal control tokens by 75$\times$
(2{,}024 vs.\ 27). During optimization, Figure~\ref{fig:chunk_loss} shows
lower training loss on every matched batch (mean 1.03 vs.\ 1.25), indicating
that preserving unbroken generation aligns better with the pretrained VLM
prior.

\paragraph{Cross-protocol comparison with AURA.}
We also cross-evaluate released AURA weights and \ours (Qwen3-VL-8B) under both OmniMMI PA protocols (Table~\ref{tab:aura_cross} in Appendix~\ref{app:ablation_settings}): our continuous full-history stream with committed outputs, and AURA's released script, which rebuilds the prompt each second from the latest 30 one-second clips with template-filled silence turns. \ours leads under both settings, by +15.5 PA on the continuous stream (51.5 vs.\ 36.0) and +20.0 PA on AURA's windowed script (57.5 vs.\ 37.5).

\begin{table}[t]
  \centering
  \footnotesize
  \renewcommand{\arraystretch}{1.06}
  \caption{\textbf{Concurrent child-stream scaling} (128-token answers,
  5-min history, 1\,FPS, single 80\,GB A800). \ours shares parent KV pages;
  Copy duplicates the 5-min history per child.}
  \label{tab:concurrent_scaling}
  \setlength{\tabcolsep}{5.2pt}
  \begin{tabular}{@{}crrrrr@{}}
    \toprule
    & \multicolumn{2}{c}{\textbf{Extra KV}} & \multicolumn{2}{c}{\textbf{Parent (ms)}} & \textbf{Child} \\
    \cmidrule(lr){2-3}\cmidrule(lr){4-5}
    $M$ & \multicolumn{1}{c}{\ours{} {\scriptsize(MiB)}} & \multicolumn{1}{c}{Copy {\scriptsize(GiB)}} & \multicolumn{1}{c}{Med.} & \multicolumn{1}{c}{P90} & \multicolumn{1}{c}{{\scriptsize(tok/s)}} \\
    \midrule
    0 & 0.0   & 0.0  & 104.6 & 119.2 & \multicolumn{1}{c}{--} \\
    1 & 20.3  & 4.9  & 127.0 & 141.6 & 53.1  \\
    2 & 40.5  & 9.9  & 129.8 & 147.5 & 95.3  \\
    4 & 81.0  & 19.8 & 190.0 & 225.1 & 131.9 \\
    8 & 162.0 & 39.5 & 241.3 & 287.8 & 161.2 \\
    \bottomrule
  \end{tabular}
\end{table}

\paragraph{Execution strategy, concurrency, and perception latency.}
Figure~\ref{fig:latency} compares blocking decode (JoyAI-VL and AURA), KV-cache
merging (replaying and merging an asynchronous branch's cache back into the
parent stream), and fork-and-commit under matched answer lengths on a single
A800 GPU, isolating parent-step overhead during active child decoding. When a child finishes,
committing its text into the next parent prefill adds a one-off 29--35\,ms for
30--128 tokens, or 250\,ms at 1{,}024 tokens, keeping total commit-step latency
within 133--358\,ms. Table~\ref{tab:concurrent_scaling} scales concurrent
active children $M$ over a 5-minute history: sharing parent KV pages cuts
8-stream extra cache by 249$\times$ relative to history duplication while
scaling aggregate child throughput to 161\,tok/s and keeping parent-step
latency well below the 1\,s frame interval. In a 10-minute sustained stress
test spawning a 128-token child every 2\,s (300 children, up to $M=6$ active,
growing context to 129K tokens), parent-step latency stays at 149\,ms median
and 374\,ms P99, against 95 / 141\,ms control-only, with 46\,tok/s median child
decoding and zero frame backlog.

\section{Conclusion}
\label{sec:conclusion}

We presented \ours, a unified video VLM for offline understanding and full-duplex streaming interaction. Separating a persistent perception parent from forked answer-generating children over shared KV pages preserves unbroken autoregressive answers without stalling incoming frames, while response-ended training, question-first offline serialization (QVA), and \loss align supervision with inference. Our controlled experiments confirm that simply placing the question before the video in offline QA lifts proactive streaming while largely preserving offline accuracy, and that fork-and-commit keeps perception delay flat as answers grow. Because each child decodes from a frozen snapshot, an in-flight reply does not revise itself mid-sentence as later frames arrive. Supporting selective mid-reply revision on top of forked streams is a natural next step.

{
    \small
    \bibliographystyle{ieeenat_fullname}
    \bibliography{main}
}

\clearpage
\maketitlesupplementary
\appendix

\noindent This supplementary material is organized as follows:
\begin{itemize}
  \item In Appendix~\ref{app:data_construction}, we provide training
  hyperparameters, the simulated commit-delay schedule, serving deployment
  notes, and a multi-query streaming training interaction example.
  \item In Appendix~\ref{app:ablation_settings}, we specify the training budgets
  and evaluation protocols for our controlled ablations.
  \item In Appendix~\ref{app:streaming_full}, we complement the category-level
  summary in Table~\ref{tab:streaming_main} with per-task results on
  StreamingBench and OVO-Bench.
  \item In Appendix~\ref{app:joyai_settings}, we detail our evaluation
  settings for JoyAI-VL-Interaction~\cite{yao2026joyai}, covering
  recent-window QA, proactive tasks, and metrics.
  \item In Appendix~\ref{app:offline_full}, we list the frame and pixel
  settings for offline benchmarks and report the full offline results.
  \item Finally, in Appendix~\ref{app:qualitative}, we present qualitative
  examples of \ours in live scene narration, memory-based question answering,
  and rapid scene-change understanding.
\end{itemize}

\section{Training and Deployment Details}
\label{app:data_construction}

\paragraph{Simulated commit delay and optimization.}
For response-ended samples (Section~\ref{sec:training_objectives}), the
simulated generation delay for an answer of $c_j$ characters is instantiated as
$\delta_j = \min(15\,\mathrm{s},\, (3\,\mathrm{s} + c_j/40)\,u_j)$ with
$u_j \sim \mathrm{Uniform}[0.7, 1.3]$, and the completed answer is committed at
the first observation step at or after $\tau_j + \delta_j$. All parameters
(vision encoder, projector, and language model) are jointly fine-tuned in BF16
with a global batch size of 64 packed sequences of 32{,}768 tokens, peak
learning rate $1\times 10^{-5}$ with 200 warm-up steps and cosine decay, and
4{,}096--131{,}072 pixels per frame.

\paragraph{Serving deployment notes.}
In long sessions, the parent stream stays within a bounded context window by
rolling onto recent frames while carrying earlier queries and committed answers
forward as a compact text archive, leaving active children unaffected on their
forked causal states. Upon a user interruption, the controller cancels an
in-flight branch or commits only its delivered prefix. Token-level gating also
accommodates optional modes such as on-demand live captioning beyond our binary
control set.

\begin{figure*}[t]
    \centering
    \includegraphics[width=\textwidth]{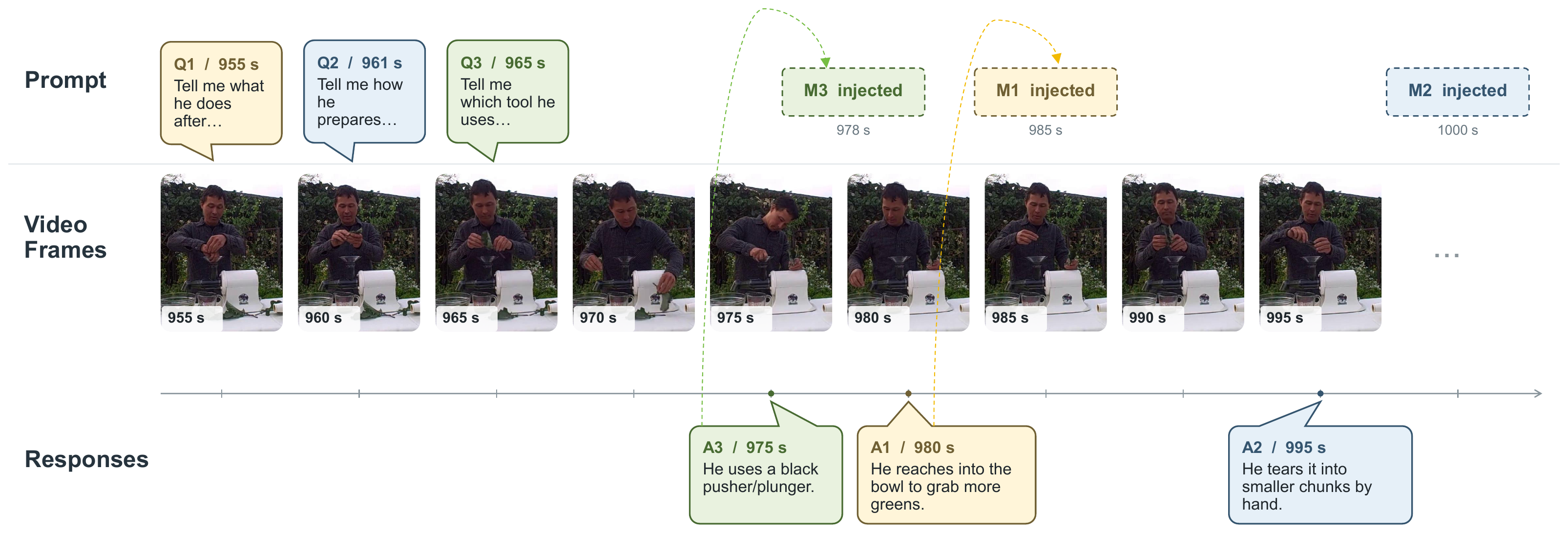}
    \caption{\textbf{Training data examples.} Streaming question-answering data: questions may arrive at any point during the video, requiring the model to continuously monitor the video and prepare to answer them.}
    \label{fig:data}
\end{figure*}

\paragraph{Multi-query training interaction.}
Figure~\ref{fig:data} illustrates a resulting multi-query streaming training
interaction constructed via Section~\ref{sec:data}, showing out-of-order
response triggers and delayed memory commits.

\section{Ablation Settings}
\label{app:ablation_settings}

\paragraph{Data and loss ablations (Tables~\ref{tab:data_ablation} and~\ref{tab:loss_ablation}).}
All variants fine-tune Qwen3-VL-8B for 1K steps under a matched token budget of
64 packed sequences of 32{,}768 tokens per step ($\approx$2.1B tokens). When a
data subset is removed, the remaining sources fill the same token budget
proportionally.

\paragraph{Fork vs.\ interleaved chunking (Table~\ref{tab:fork_vs_chunk} and Figure~\ref{fig:chunk_loss}).}
Both models initialize from Qwen3-VL-8B-Instruct and train on the same 5{,}120
streaming events (4{,}096 streaming QA and 1{,}024 long narrations) for 3
epochs (93 steps, global batch size 32 packed 32{,}768-token sequences,
identical batch order; Figure~\ref{fig:chunk_loss} plots the first epoch), verified to have zero source-video overlap with all
evaluation benchmarks. Both share identical prefixes, prompts, and delayed
structured memories up to each trigger step, and are audited token-for-token
for matched active supervision (463{,}923 tokens for Fork vs.\ 469{,}043 for
Interleaved, differing only by the single termination marker on the final
chunk). The interleaved baseline splits each answer body into dynamic chunks of
$k \sim \mathrm{Uniform}[8, 24]$ tokens (mean 2.51 chunks per event)
interleaved with subsequent 1\,FPS frames, masking intermediate turn-end tokens
and supervising the final chunk termination. At inference, both run unlocked
real-time 1\,s decoding on one A800 GPU (31--34\,tok/s). LiveSports-3K
CC~\cite{chen2025livecc} is evaluated across 1{,}702 events using
order-swapped pairwise judging on the 1{,}188 events where both models respond
(and against GPT-4o on both-responding events). VideoMME (w/o subtitles) uses
uniform 32-frame sampling, under which the base Qwen3-VL-8B-Instruct scores
63.4.

\begin{table}[t]
  \centering
  \footnotesize
  \renewcommand{\arraystretch}{1.04}
  \caption{\textbf{Cross-protocol comparison with AURA} on OmniMMI PA
  (Qwen3-VL-8B, \%). Continuous: \ours full-history stream; Windowed:
  AURA released 30\,s windowed script.}
  \label{tab:aura_cross}
  \setlength{\tabcolsep}{6.0pt}
  \begin{tabular}{lcc}
    \toprule
    \textbf{Model} & \textbf{Continuous} & \textbf{Windowed} \\
    \midrule
    AURA & 36.0 & 37.5 \\
    \rowcolor{oursgreen!9}
    \ours (Ours) & \textbf{51.5} & \textbf{57.5} \\
    \bottomrule
  \end{tabular}
\end{table}

\section{Full Streaming Benchmark Results}
\label{app:streaming_full}

Tables~\ref{tab:streamingbench} and~\ref{tab:ovobench} report per-task results
on StreamingBench and OVO-Bench. Table~\ref{tab:streaming_main} in the
main text summarizes their category-level scores.

\begin{table*}[tp]
  \renewcommand{\arraystretch}{1.15}
  \caption{Quantitative comparison on StreamingBench in terms of accuracy (\%). We report performance on each fine-grained task, along with the average results for Real-Time Visual Understanding (RTVU), Omni-Source Understanding (OSU), Contextual Understanding (CU), and the overall average. Higher scores are better. Bold and underline mark the highest and second-highest reported scores among open-source models and ours; protocols differ. -- denotes unavailable results. For \ours, All is weighted over 4,495 questions, excluding five questions from one corrupted video.}
  \label{tab:streamingbench}
  \centering
  \scriptsize
  \setlength{\tabcolsep}{1.8pt}%
  \resizebox{\textwidth}{!}{%
  \begin{tabular}{@{}ll*{21}{c}@{}}
    \toprule
    \multirow{2}{*}{\textbf{Method}} & \multicolumn{11}{c}{\textbf{RTVU}} & \multicolumn{5}{c}{\textbf{OSU}} & \multicolumn{5}{c}{\textbf{CU}} & \multirow{2}{*}{\textbf{All}} \\
    \cmidrule(lr){2-12}
    \cmidrule(lr){13-17}
    \cmidrule(lr){18-22}
    & OP & CR & CS & ATP & EU & TR & PR & SU & ACP & CT & Avg & ER & SCU & SD & MA & Avg & MCU & ACU & SQA & PO & Avg & \\
    \midrule
    \multicolumn{23}{c}{\textit{Proprietary Models}} \\
    \midrule
    GPT-4o & 77.1 & 80.5 & 83.9 & 76.5 & 70.2 & 83.8 & 66.7 & 62.2 & 69.1 & 49.2 & 73.3 & 41.2 & 37.2 & 43.6 & 56.0 & 44.5 & 38.4 & 41.2 & 32.8 & 56.9 & 38.7 & 60.2 \\
    Gemini-1.5-Pro & 79.0 & 80.5 & 83.5 & 79.7 & 80.0 & 84.7 & 77.8 & 64.2 & 72.0 & 48.7 & 75.7 & 46.8 & 39.6 & 74.9 & 80.0 & 60.2 & 40.7 & 51.4 & 54.8 & 45.1 & 48.7 & 67.1 \\
    \midrule
    \multicolumn{23}{c}{\textit{Open-Source Models}} \\
    \midrule
    StreamAgent & 79.6 & 78.3 & 79.3 & 75.9 & 74.7 & 76.9 & 82.9 & 66.3 & 73.7 & 55.4 & 74.3 & 35.9 & 26.3 & 38.9 & 44.0 & 36.3 & 30.3 & 39.7 & 39.6 & 28.9 & 34.6 & 57.0 \\
    ViSpeak & 79.8 & 71.1 & 81.4 & 78.8 & 74.5 & 70.1 & 63.9 & 64.2 & 71.4 & 28.0 & 70.4 & 47.2 & \underline{56.4} & 61.6 & \underline{81.2} & 61.6 & 36.4 & 49.2 & 39.2 & 50.8 & 43.9 & 62.6 \\
    Qwen3-VL-8B-Inst. & 80.1 & 76.6 & 81.1 & 81.1 & 77.0 & 73.2 & 80.6 & 63.4 & 68.8 & \textbf{57.0} & 74.1 & 44.4 & 27.2 & 46.4 & 49.6 & 41.9 & 30.0 & 38.4 & 38.0 & 52.8 & 39.8 & 59.3 \\
    MiniCPM-o-4.5 & 80.9 & \textbf{88.3} & 82.0 & 85.0 & 78.9 & 85.4 & 78.7 & 67.1 & 75.6 & \underline{56.0} & 78.2 & 44.4 & 28.0 & 41.6 & 54.4 & 42.1 & 35.2 & 44.0 & 51.2 & 47.6 & 44.5 & 62.7 \\
    JoyAI-VL-Int. & -- & -- & -- & -- & -- & -- & -- & -- & -- & -- & \underline{83.2} & -- & -- & -- & -- & 53.7 & 37.2 & 51.6 & 53.6 & 39.6 & -- & -- \\
    AURA & \underline{87.5} & 84.4 & \underline{93.4} & 89.5 & 83.2 & 87.9 & \textbf{86.1} & 76.4 & \underline{82.4} & 47.7 & \underline{83.2} & 56.4 & 48.4 & \underline{62.8} & 80.4 & 62.0 & \underline{54.8} & \textbf{70.8} & \underline{57.2} & 53.2 & 59.0 & 73.1 \\
    \midrule
    \multicolumn{23}{c}{\textit{Ours}} \\
    \midrule
    \textbf{\ours (Qwen3-VL-8B)} & \underline{87.5} & \underline{87.5} & \textbf{93.7} & \underline{91.6} & \underline{86.0} & \underline{92.8} & \underline{84.3} & \underline{77.2} & \textbf{83.5} & 23.9 & 82.9 & \underline{57.2} & 52.8 & 60.0 & 78.4 & \underline{62.1} & 51.2 & 68.4 & \textbf{60.0} & \underline{64.4} & \underline{61.0} & \underline{73.4} \\
    \textbf{\ours (Qwen3.5-9B)} & \textbf{90.2} & 83.6 & 91.5 & \textbf{91.9} & \textbf{89.2} & \textbf{94.4} & 83.3 & \textbf{80.1} & 81.0 & 27.7 & \textbf{83.4} & \textbf{61.6} & \textbf{60.0} & \textbf{64.4} & \textbf{83.2} & \textbf{67.3} & \textbf{63.6} & \underline{68.8} & \textbf{60.0} & \textbf{70.0} & \textbf{65.6} & \textbf{75.9} \\
    \bottomrule
  \end{tabular}%
  }
\end{table*}

\begin{table*}[tp]
  \renewcommand{\arraystretch}{1.15}
  \caption{Quantitative comparison on OVO-Bench in terms of accuracy (\%). We report performance on each fine-grained task, along with the average results for Real-Time Visual Perception (RTVP), Backward Tracing (BT), Forward Active Responding (FAR), and the overall average. Higher scores are better. Bold and underline mark the highest and second-highest reported scores among open-source models and ours; protocols differ. -- denotes unavailable results. For \ours, All is the macro-average of RTVP, BT, and FAR.}
  \label{tab:ovobench}
  \centering
  \footnotesize
  \setlength{\tabcolsep}{3.0pt}%
  \resizebox{\textwidth}{!}{%
  \begin{tabular}{@{}ll*{15}{c}@{}}
    \toprule
    \multirow{2}{*}{\textbf{Method}} & \multicolumn{7}{c}{\textbf{RTVP}} & \multicolumn{4}{c}{\textbf{BT}} & \multicolumn{4}{c}{\textbf{FAR}} & \multirow{2}{*}{\textbf{All}} \\
    \cmidrule(lr){2-8}
    \cmidrule(lr){9-12}
    \cmidrule(lr){13-16}
    & OCR & ACR & ATR & STU & FPD & OJR & Avg & EPM & ASI & HLD & Avg & REC & SSR & CRR & Avg & \\
    \midrule
    \multicolumn{17}{c}{\textit{Proprietary Models}} \\
    \midrule
    GPT-4o & 69.8 & 64.2 & 71.6 & 51.1 & 70.3 & 59.8 & 64.5 & 57.9 & 75.7 & 48.7 & 60.8 & 73.2 & 27.6 & 59.4 & 53.4 & 59.5 \\
    Gemini-1.5-Pro & 85.9 & 67.0 & 79.3 & 58.4 & 63.4 & 62.0 & 69.3 & 58.6 & 76.4 & 52.6 & 62.5 & 35.5 & 74.2 & 61.7 & 57.2 & 63.0 \\
    \midrule
    \multicolumn{17}{c}{\textit{Open-Source Models}} \\
    \midrule
    StreamAgent & 71.2 & 53.2 & 63.6 & 53.9 & 67.3 & 58.7 & 61.3 & 54.8 & 58.1 & 25.8 & 41.7 & 35.9 & 48.4 & 52.0 & 45.4 & 49.4 \\
    Streamo-7B & 77.2 & 66.1 & 76.7 & 45.5 & 66.3 & 72.8 & 67.4 & 55.6 & 58.1 & 33.9 & 49.2 & 30.8 & 57.6 & \textbf{82.5} & \underline{57.0} & 57.9 \\
    ViSpeak & 75.2 & 58.7 & 71.6 & 51.1 & 74.3 & 66.9 & 66.3 & \underline{59.9} & 48.7 & \textbf{64.0} & 57.5 & 33.8 & 68.5 & 60.4 & 54.3 & 61.1 \\
    MiniCPM-o-4.5 & 73.2 & 65.1 & 75.0 & 59.0 & 69.3 & 62.5 & 67.3 & 55.2 & 66.9 & 45.7 & 55.9 & \textbf{43.0} & 66.0 & 58.8 & 55.9 & 59.7 \\
    Qwen3-VL-8B-Inst. & 54.5 & 58.7 & 68.5 & \textbf{70.3} & 68.1 & 49.5 & 61.6 & 58.8 & 41.1 & 23.1 & 41.0 & 21.2 & 51.3 & 40.4 & 37.7 & 46.8 \\
    JoyAI-VL-Int. & -- & -- & -- & -- & -- & -- & 76.4 & -- & -- & -- & 53.3 & 34.1 & 72.3 & 57.5 & 54.6 & -- \\
    AURA & \underline{89.9} & \underline{79.8} & 80.2 & \underline{70.2} & \underline{77.2} & \textbf{81.5} & \underline{79.8} & 54.9 & \underline{67.6} & \underline{58.6} & \underline{60.4} & 30.4 & \underline{75.8} & \underline{61.3} & 55.8 & 65.3 \\
    \midrule
    \multicolumn{17}{c}{\textit{Ours}} \\
    \midrule
    \textbf{\ours (Qwen3-VL-8B)} & \textbf{91.9} & \textbf{82.6} & \textbf{87.9} & 68.0 & 75.2 & \underline{79.3} & \textbf{80.8} & 59.6 & \textbf{68.2} & 53.2 & \underline{60.4} & \underline{40.8} & \textbf{76.0} & 60.0 & \textbf{58.9} & \textbf{66.7} \\
    \textbf{\ours (Qwen3.5-9B)} & \textbf{91.9} & \underline{79.8} & \underline{81.9} & 66.9 & \textbf{79.2} & 76.1 & 79.3 & \textbf{62.3} & \textbf{68.2} & 56.5 & \textbf{62.3} & 38.1 & 73.3 & 57.5 & 56.3 & \underline{66.0} \\
    \bottomrule
  \end{tabular}%
  }
\end{table*}

\section{JoyAI Evaluation Settings}
\label{app:joyai_settings}

\paragraph{Recent-window QA.}
Each query uses up to 30 of the most recent frames within its allowed
temporal interval, sampled at 1\,FPS with timestamps. Images use a minimum
of 4,096 pixels and a maximum of 200,000 pixels. We use the original task
prompts, zero-shot greedy decoding, and a maximum of 256 generated tokens.
Qwen3.5-9B scores the generated answers using the original yes/no and 0--5
prompts, with temperature zero and thinking disabled.

\paragraph{Proactive tasks.}
For PA and PO, we report the higher score from the two evaluated
configurations for each task. PA uses a 65,536-pixel limit and measures the
accuracy of the first response time (27/200, 13.5\%). PO runs with the
summary model enabled and the background solver disabled, and measures
joint timing and answer accuracy (99/250, 39.6\%).

\paragraph{Metrics.}
FAR is the macro-average of REC, SSR, and CRR, yielding 54.6\% at 200K pixels.
Questions on which inference failed are counted as incorrect.

\section{Offline Evaluation Settings and Full Results}
\label{app:offline_full}

Offline benchmarks are evaluated with lmms-eval using uniform frame sampling
and a fixed pixel budget per frame, following the LLaVA-OneVision-2~\cite{an2026llavaov2}
evaluation settings (Table~\ref{tab:offline_settings}). Every model is evaluated under the same
settings, except that MiniCPM-o-4.5 and ViSpeak are capped at 64 and 448
frames, respectively. Table~\ref{tab:offline_full} reports the full results.

\begin{table*}[tp]
  \caption{Offline evaluation settings: number of uniformly sampled frames and
  pixel budget per frame. S / M / L: short / medium / long.}
  \label{tab:offline_settings}
  \centering
  \footnotesize
  \setlength{\tabcolsep}{8pt}
  \begin{tabular}{@{}llrr@{}}
    \toprule
    \textbf{Benchmark} & \textbf{Split} & \textbf{Frames} & \textbf{Pixels / frame} \\
    \midrule
    VideoMME, w/o subtitles & S / M / L & 128 / 256 / 640 & 321{,}489 / 136{,}900 / 102{,}400 \\
    VideoMME, w/ subtitles  & S / M / L & 128 / 256 / 640 & 233{,}289 / 128{,}164 / 84{,}100 \\
    LVBench                 & --                    & 768 & 84{,}100 \\
    VideoMME-v2, w/ subtitles & --                  & 64  & 330{,}000 \\
    VideoMME-v2, w/o subtitles & --                 & 64  & 330{,}000 \\
    TimeLens                & Charades / ANet / QVH & 128 & 153{,}664 \\
    \bottomrule
  \end{tabular}
\end{table*}

\begin{table*}[tp]
  \caption{Full offline results (\%). Overall VideoMME scores average the three
  equally sized duration splits. \textbf{Bold} and \underline{underline} mark
  the best and second best in each row. Qwen2.5-VL and Qwen3-VL denote the
  official instruction-tuned models. $^\dagger$At most 64 frames. $^\ddagger$At most 448 frames.}
  \label{tab:offline_full}
  \centering
  \footnotesize
  \setlength{\tabcolsep}{4.5pt}
  \renewcommand{\arraystretch}{1.08}
  \resizebox{\textwidth}{!}{%
  \begin{tabular}{@{}l cc cccc >{\columncolor{oursgreen!9}}c >{\columncolor{oursgreen!9}}c@{}}
    \toprule
    \textbf{Benchmark} & \shortstack{Qwen2.5-VL\\(7B)} & \shortstack{Qwen3-VL\\(8B)} & \shortstack{MiniCPM-o-4.5$^\dagger$} & \shortstack{ViSpeak$^\ddagger$} & \shortstack{JoyAI-VL-Int.} & \shortstack{AURA} & \shortstack{\ours{}\\(Qwen3-VL-8B)} & \shortstack{\ours{}\\(Qwen3.5-9B)} \\
    \midrule
    \multicolumn{9}{@{}l}{\textit{VideoMME, w/o subtitles}} \\
    \quad Short & 76.4 & \underline{79.2} & 78.8 & 72.0 & 78.4 & 77.8 & 78.6 & \textbf{80.7} \\
    \quad Medium & 66.6 & 69.8 & 68.8 & 59.4 & 70.1 & 69.9 & \textbf{72.8} & \underline{72.7} \\
    \quad Long & 54.7 & 61.9 & 57.6 & 54.7 & 61.8 & 57.9 & \underline{63.2} & \textbf{65.6} \\
    \quad Overall & 65.9 & 70.3 & 68.4 & 62.0 & 70.1 & 68.5 & \underline{71.5} & \textbf{73.0} \\
    \multicolumn{9}{@{}l}{\textit{VideoMME, w/ subtitles}} \\
    \quad Short & 78.3 & \textbf{81.8} & 79.3 & 74.3 & 80.2 & 80.6 & 80.0 & \underline{81.0} \\
    \quad Medium & 72.4 & 76.9 & 75.2 & 65.0 & 76.7 & 75.9 & \underline{78.6} & \textbf{81.0} \\
    \quad Long & 62.9 & 70.7 & 59.6 & 63.3 & \underline{72.6} & 68.3 & \underline{72.6} & \textbf{73.0} \\
    \quad Overall & 71.2 & 76.5 & 71.4 & 67.5 & 76.5 & 74.9 & \underline{77.1} & \textbf{78.3} \\
    \multicolumn{9}{@{}l}{\textit{Long video}} \\
    \quad LVBench & 44.1 & \underline{53.6} & 42.7 & 42.0 & 49.9 & 51.5 & 52.7 & \textbf{56.6} \\
    \multicolumn{9}{@{}l}{\textit{VideoMME-v2}} \\
    \quad Score, w/o subtitles & 10.1 & 13.6 & 12.0 & 8.1 & 12.3 & 11.9 & \underline{17.0} & \textbf{18.3} \\
    \quad Acc., w/o subtitles & 24.2 & 29.3 & 28.0 & 21.6 & 28.2 & 27.8 & \underline{34.1} & \textbf{36.3} \\
    \quad Score, w/ subtitles & 14.9 & 20.3 & 17.9 & 11.4 & 18.5 & 18.7 & \underline{22.3} & \textbf{24.5} \\
    \quad Acc., w/ subtitles & 31.4 & 37.2 & 35.0 & 26.8 & 35.9 & 36.2 & \underline{40.6} & \textbf{43.1} \\
    \multicolumn{9}{@{}l}{\textit{VideoMMMU}} \\
    \quad Perception & 57.0 & 70.3 & 47.3 & 46.3 & 61.7 & \textbf{78.7} & \underline{78.3} & 75.3 \\
    \quad Comprehension & 46.7 & \textbf{62.0} & 27.0 & 39.3 & 51.7 & 51.0 & \underline{55.3} & 51.7 \\
    \quad Adaptation & 28.0 & 34.7 & 25.3 & 34.0 & 37.0 & 35.7 & \underline{38.3} & \textbf{42.7} \\
    \multicolumn{9}{@{}l}{\textit{TimeLens (mIoU)}} \\
    \quad Charades & 34.1 & 43.0 & 7.4 & 8.7 & \underline{43.7} & 36.4 & 41.2 & \textbf{44.9} \\
    \quad ActivityNet & 26.9 & 41.3 & 9.3 & 3.8 & 44.4 & 27.9 & \underline{45.6} & \textbf{49.3} \\
    \quad QVHighlights & 28.9 & 56.0 & 8.1 & 3.4 & 59.8 & 38.3 & \underline{62.1} & \textbf{65.3} \\
    \bottomrule
  \end{tabular}%
  }
\end{table*}

\section{Qualitative Examples}
\label{app:qualitative}

\begin{figure*}[tp]
    \centering
    \includegraphics[width=\textwidth]{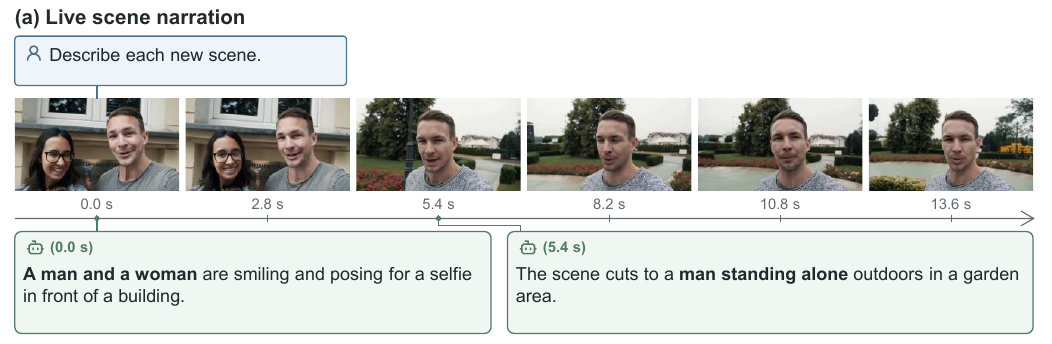}
    \includegraphics[width=\textwidth]{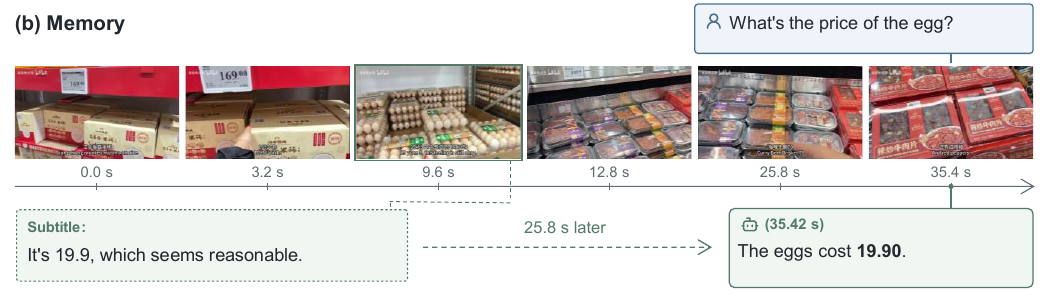}
    \includegraphics[width=\textwidth]{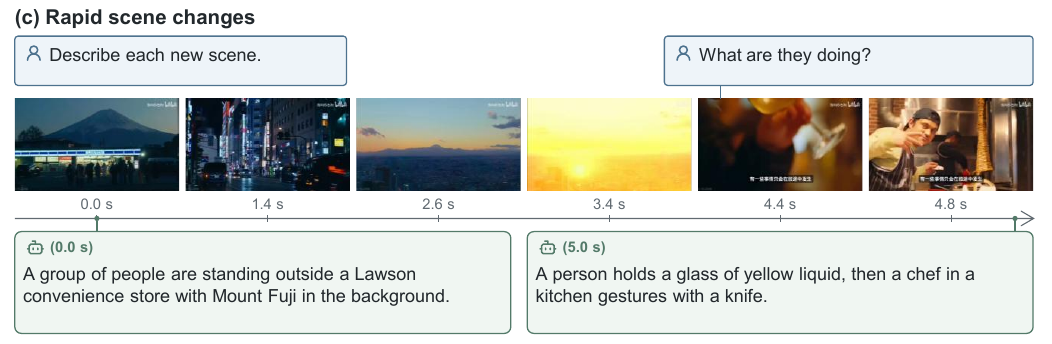}
    \caption{\textbf{Qualitative examples} of \ours in three usage modes: live scene narration, memory-based question answering, and rapid scene-change understanding.}
    \label{fig:infer_examples}
\end{figure*}

Figure~\ref{fig:infer_examples} shows inference examples of \ours.

\end{document}